# DrugArc: Evaluating AI Agents from Scientific Investigation to Drug Development Decisions

**Ryan Kim*, Euijong Jung, Sang Lee**

Eigen Bio

* Corresponding author: ryan@eigenbioai.com

Author emails: euijong@eigenbioai.com; sang@eigenbioai.com

## Abstract

Drug development objectives define which scientific questions must be answered and what evidence can support the next research action. We introduce DrugArc, an oncology-led benchmark of 191 research tasks spanning seven areas of therapeutic discovery and development. Tasks require evidence acquisition, quantitative analysis, biological or clinical interpretation, and, where appropriate, a justified next research action. Task-specific rubrics distinguish graded scientific performance, Criterion Success Rate (CSR), and Task Success Rate (TSR), the proportion of runs meeting all required scientific criteria. Across 95 matched tasks evaluated by nine models, mean normalized scientific task scores ranged from 29.3 to 81.4 out of 100. In a repeated evaluation of 24 tasks with eight models (384 assignments with numeric grades after recovery), CSR was 53.5% and TSR was 18.5% (71/384). Of 44 runs scoring at least 75/100, 13 failed a required criterion. A complementary nine-model comparison evaluates CSR and TSR on 21 matched tasks. In an illustrative biomarker task, comparing treatment effects across CD73 expression strata supported retaining the marker for prospective evaluation rather than restricting enrollment on the basis of an exploratory subgroup signal. Case audits and judgment dependency maps distinguish scientific progress from unresolved evidentiary requirements. DrugArc provides an integrated framework for evaluating rigorous scientific investigation and the judgment needed to advance therapeutic discovery and development.

## 1. Introduction

In a randomized phase Ib/II trial in metastatic pancreatic ductal adenocarcinoma, the primary efficacy endpoint was not met, yet an exploratory subgroup analysis suggested a survival benefit with the experimental combination in patients with high CD73 expression [1, 2]. Would this finding justify restricting a confirmatory study to CD73-high patients? In one DrugArc task, the submitted analysis compared the treatment effect estimates between high- and low-expression strata. The resulting interaction contrasts were uncertain, and the agent recommended retaining CD73 as a candidate for prospective randomized evaluation while deferring a CD73-high-only confirmatory study. The distinction between prognostic association and prediction of differential treatment benefit changes the scientific evidence needed to address the development objective.

Drug discovery poses analogous questions well before patient selection. A comparison of treatment-only responses does not establish whether a regulator retains its effect under treatment; a compound-associated molecular change does not establish every pharmacological effect reported for a group of compounds; and tumor drug exposure does not independently establish target engagement. Answering these questions requires substantive scientific work: reconstructing cohorts, choosing appropriate units and comparisons, performing quantitative analyses, and assessing biological mechanisms and alternative explanations. These competencies are central evaluation targets in their own right.

The research objective gives this work direction by specifying what needs to be established, while the quality and scope of the evidence determine which conclusions are defensible. A finding may support a mechanistic hypothesis, a replication experiment, or a narrower development step without supporting the originally contemplated action. When decisive evidence is reachable, identifying what is missing and obtaining it are themselves part of the investigation. Evaluating these linked capabilities therefore requires a framework that captures both scientific progress and fulfillment of the evidentiary requirements of the task.

Existing benchmarks assess expert-level life science knowledge and judgment [3], multistep biological data analysis [4], wet-lab decisions [5], and biomedical analytical traces [6]. Recent drug discovery benchmarks also evaluate agent workflows in preclinical pharmacology, early discovery, and clinical trial development [7, 8, 9]. DrugArc evaluates scientific investigations across therapeutic development areas, with complementary measures of the quality of the research and fulfillment of the task-specific scientific requirements.

We introduce DrugArc, an oncology-led catalog of 191 research tasks spanning seven therapeutic development areas. The framework makes three contributions:

- Integrated scientific research tasks. Each case specifies a research objective, starting evidence, access conditions, and deliverables. Scientific analysis is evaluated within the research question it is intended to address, including the development action when required by the commission.

- Multilevel evaluation outcomes. A normalized scientific task score captures graded performance on the rubric, including analytical work, interpretation, and the requested recommendation. Criterion Success Rate (CSR) measures attainment of applicable rubric criteria, while Task Success Rate (TSR) measures the proportion of assigned runs passing all required criteria. These complementary outcomes separate graded proficiency, criterion-level progress, and joint task success.

- Dependency-aware diagnosis. Declared relationships between scientific judgments provide a structure for locating failures across evidence acquisition, analysis, interpretation, and the final research handoff.

The objective is to evaluate the translation of rigorous scientific investigation into defensible drug development decisions without reducing science to decision correctness. We demonstrate the framework using matched model comparisons, repeated assignment-level task success results, and selected case audits. The resulting evaluation structure motivates future environments and training signals for scientific agents that can investigate questions, recognize uncertainty, and adapt their research actions to the evidence obtained.

# 2. Related work

Scientific research benchmarks increasingly evaluate capabilities that extend beyond factual knowledge. LAB-Bench and LABBench2 assess practical biology research capabilities, including literature and database use, data interpretation, and related scientific tasks [10, 11]. LifeSciBench evaluates realistic expert-level life science work with rubrics spanning scientific analysis and professional judgment [3]. BixBench and BixBench3 address executable, multistep computational biology analyses, with BixBench3 extending evaluation to study-scale artifacts [4, 12]. DiscoveryBench organizes data-driven discovery tasks [13]; BiomniBench evaluates the research trajectory using task-specific scientific rubrics [6]. These approaches share the objective of measuring substantive scientific work.

Benchmarks for therapeutic development are especially relevant. DrugDiscoveryBench evaluates early-stage computational discovery workflows using verifiable tasks grounded in real research artifacts [7]. TxBench-PP evaluates small-molecule preclinical pharmacology decisions from assay evidence with deterministic endpoint grading [8]. TrialAgentBench uses simulated trial data and multi-phase development programs to evaluate clinical analysis and long-horizon decisions under resource constraints [9]. DrugGym models the economics and stochastic progression of compound discovery campaigns [14]. Gamow Labs' LabBench evaluates decisions and experimental design from historical wet-lab records [5].

DrugArc complements these efforts by combining scientific investigation and the use of its findings across seven therapeutic development areas, including disease biology, target validation, preclinical development, patient selection, clinical programs, and repurposing. Its task-specific rubrics distinguish graded research proficiency, attainment of individual scientific requirements, and joint task success. Where interactive evidence access is provided, a missing observation can be distinguished from an unsupported inference on adequate evidence. The declared dependencies among judgments provide a representation for targeted diagnostic evaluations.

These contributions are complementary to assessment of discovery novelty, computational artifact reconstruction, deterministic endpoint correctness, and simulated program utility. We do not equate a justified development recommendation with experimental validation, or claim that the integration of analysis and decision-making is unique to DrugArc.

# 3. Benchmark design and composition

## 3.1 Scientific investigation within a development commission

Each brief specifies the research objective, starting information, deliverables, and access rules. The scientific work can require constructing cohorts, linking samples and patient records, implementing quantitative comparisons, integrating experimental measurements, and testing assumptions that determine whether a result is interpretable. A specimen-level count may answer an assay quality-control question, while a patient eligibility claim may require patient-level aggregation. The cases in Section 5.3 illustrate how scientifically valid analysis is necessary to resolve these research objectives.

In tasks that evaluate autonomous choice, the analysis or next request is left open. A data dictionary can make a comparison discoverable and leave its relevance for the agent to establish. A prescribed-analysis task addresses a narrower question about execution and interpretation. The framework accommodates both task types rather than requiring identical investigation sequences or treating every task as an open-ended discovery exercise.

The action at stake determines the primary category, not the analytical method. Switching compounds while retaining a target belongs to candidate development; selecting a testing stratum belongs to biomarker and patient selection. Two tasks can require similar statistical or biological reasoning while addressing different development decisions, and the intended use of the findings determines which comparisons and scientific judgments are required.

A source study supplies measurements and their scope. Task design specifies the research objective, initial evidence, requested output, and, where relevant, access limits or decision thresholds. This creates a defined evidentiary problem while allowing scientifically valid alternative analyses. For example, the colorectal single-cell case requires both a donor-level comparison and examination of how missing measurements affect the eligible population (Section 5.3); neither a descriptive calculation alone nor an unsupported recommendation satisfies the scientific objective. Task-defined thresholds are not general clinical recommendations.

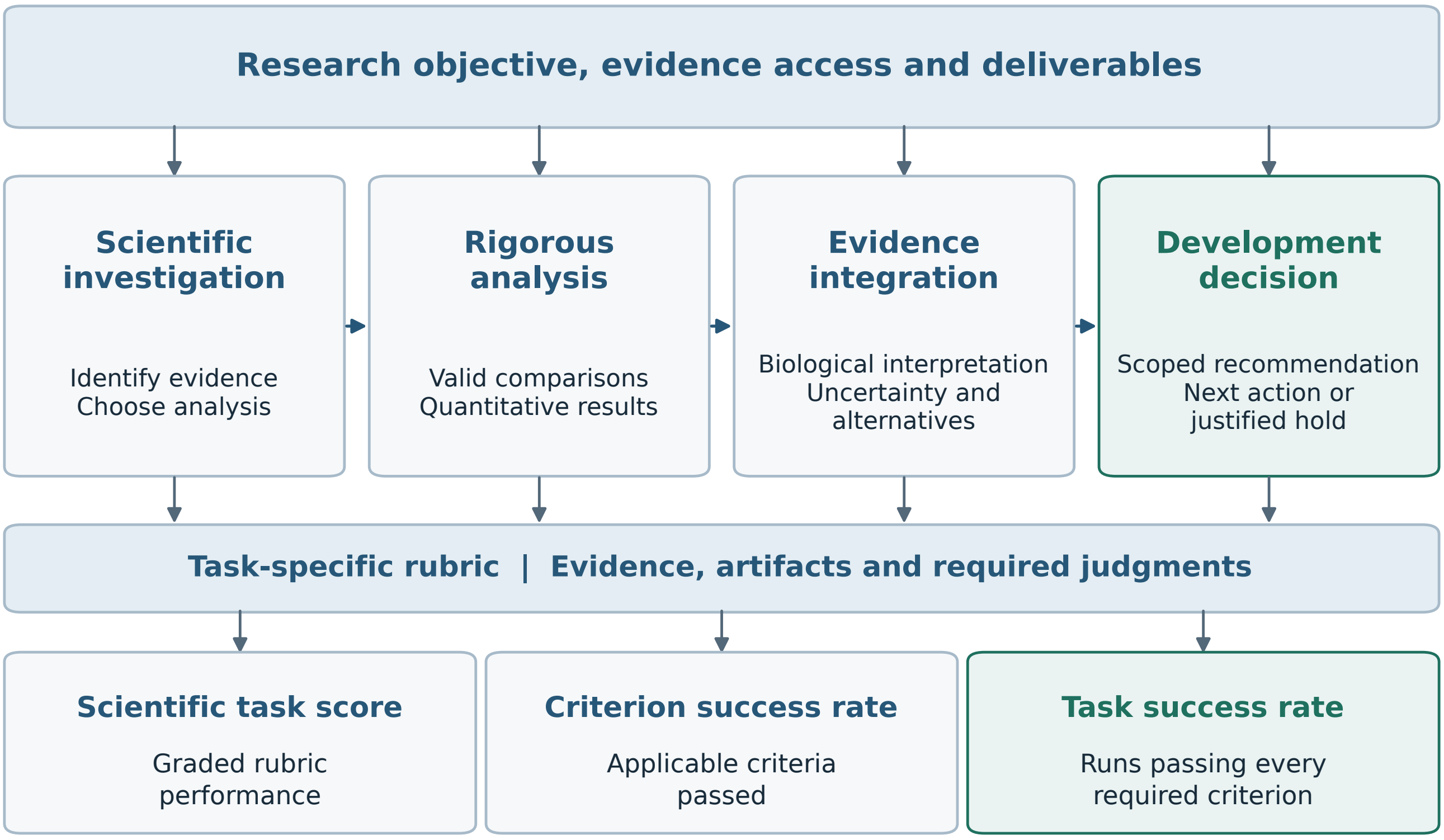

Figure 1 | DrugArc integrates scientific investigation and development judgment. The framework evaluates the work needed to investigate a research question and the use of that work in a research recommendation. Evidence access and task-specific rubrics connect the stages; scientific task scores, criterion success, and task success summarize complementary outcomes. The schematic is conceptual, not a measured stage-wise performance model or a prescribed sequence for every task.

### 3.2 Seven decision areas

**Table 1 | Composition of DrugArc. Counts refer to distinct task IDs; the illustrative investigations are not uniform requirements for every task in an area. Appendix A.1 describes the evaluation coverage.**

| Development area | Illustrative scientific investigation and research decision | Tasks |
| --- | --- | --- |
| Disease signals and subtypes | Reconstruct donor-level comparisons and assess missingness; determine whether a disease signal warrants follow-up. | 63 |
| Phenotypes and mechanisms | Evaluate spatial or molecular comparisons; choose replication or follow-up that distinguishes alternative explanations. | 22 |
| Target validation | Assess perturbation and treatment-specific effects; decide whether functional evidence warrants target follow-up. | 20 |
| Candidate and preclinical development | Link compound, dose, cell line, and assay evidence; choose which candidate to test or advance. | 20 |
| Biomarkers and patient selection | Compare treatment effects across marker strata; decide which biomarker or population warrants follow-up. | 26 |
| Clinical program decisions | Reconstruct and reconcile clinical outcome evidence; decide whether to continue, revise, or pause a program. | 20 |
| Indications and repurposing | Integrate exposure, mechanistic, and clinical evidence; assess a new indication and the required follow-up. | 20 |
| **Total** | | **191** |

### 3.3 Evidence and artifacts

Where a task provides interactive evidence access, the evaluation records the initially available evidence, actual requests and returns, and submitted artifacts. Fixed-evidence tasks evaluate research reasoning over the supplied materials. An evidence-selection error is observable when a reachable record that could materially resolve a research question is not obtained. When accessible evidence is insufficient, a justified scoped deferral can satisfy the task. Executable artifacts enable numerical checks separately from the interpretation of their results.

## 4. Scientific evaluation

### 4.1 Decision-specific rubrics

A task identifies a research case; a condition specifies the starting evidence and access rules; an assignment is one scheduled model execution on a condition and repeat. Related tasks may share a parent study. Each task-specific rubric identifies the scientific work and judgments needed to address the research objective, including the downstream decision where specified. For cases with criterion-level specifications, each check defines the evaluation unit, required evidence or inference, applicability, and what constitutes adequate, partial, or failed work. It also specifies scientifically valid alternatives, when a hold is justified, and where expert review is needed. This structure supports assessment of research quality without requiring a particular answer wording or prescriptive analysis path.

A check is tied to the claim the decision requires. It can accept a scientifically equivalent analysis or a justified hold on an unresolved claim while still crediting results that remain usable. An unsupported assertion, an omitted requirement, and an alternative that calls for expert interpretation receive separate judgments. Appendix A.4 gives examples of how these boundaries are specified.

## 4.2 Scientific task scores, criterion success, and task success

Scientific task scores quantify graded performance across the applicable rubric, including valid calculations, comparison design, source linkage, interpretation, and the requested recommendation where applicable. The metric measures scientific proficiency across the research objective, rather than analytical accuracy in isolation. For model comparison, we normalize a recorded score $s$ by its applicable maximum $s_{max}$, yielding $100s/s_{max}$. We first average eligible repeat grades within each task, then weight the matched task means equally. Comparisons use common task identifiers, evidence conditions, and scoring contracts. The single interval-valued grade in the 95-task comparison is summarized by its midpoint, with sensitivity bounds reported in Appendix A.1. Evaluation procedures and repeat counts are documented in Appendix A.1–A.2.

Criterion success denotes a pass on an individually rated applicable scientific criterion. In the 24-task decision-focused evaluation, which uses a 0–4 proficiency scale, a scored criterion passes when it attains at least 2 (adequate work) and has no material scientific error. Explicit not-applicable criteria are excluded. For each run, CSR is the fraction of applicable scored criteria passed; we report the mean of these fractions across runs with complete criterion records, and also provide pooled counts. This measures progress without treating proficiency points as binary passes or disproportionately weighting tasks with more criteria. A criterion can concern analysis, interpretation, or a research judgment; it is not necessarily an independently executed or time-ordered milestone.

Task success is a complementary binary outcome: a run succeeds when it passes all applicable required scientific criteria under its task rubric. A justified decision to defer or stop can count as success when supported by the evidence; a plausible recommendation without its required scientific foundations cannot. TSR is the proportion of assigned runs meeting the full criterion contract. Missing submissions or unresolved grades are not assigned zero scientific task scores. In comparisons on the shared 21-task graded subset, TSR is computed on that subset, while the full-panel TSR retains all assigned runs. CSR and TSR measure complementary levels of task achievement, not prospective experimental outcomes.

The proficiency rubric distinguishes adequate work from stronger work that tests a consequential assumption or rules out a plausible alternative. The highest grade requires a further check on a distinct uncertainty. Correct units, linkage, comparison groups, and ordinary uncertainty handling are part of adequacy when relevant. An additional calculation earns higher-tier credit only if it affects the credibility or interpretation of the result or decision. Other archives use their original point scales, which we preserve in the corresponding analyses.

A material scientific error precludes task success under the relevant contract. We keep the affected judgment separate from grounded work elsewhere in the submission. For example, a reproducible calculation may still use an ineligible comparator. A grounded recommendation can coexist with an unsupported claim about mechanism or clinical benefit. The full submission is needed in both cases to determine what a team can use.

We distinguish three sources of assessment evidence: execution records establish which information was accessible and obtained; replay or direct recalculation checks the submitted quantitative work; and scientific review assesses the inference and action supported by those results. Automated graders apply the task rubrics, while selected scientific cases are also examined against returned evidence. The decision-focused panel uses automated criterion ratings. A failed execution, missing grade, and material scientific error are recorded separately. The selected grader calibration is reported in Section 5.6.

## 4.3 Why dependencies matter for diagnosing failures

A rubric can tell us that a recommendation lacked scientific support. The same failed criterion can arise because the agent never obtained a necessary result, because earlier work produced an invalid result, or because the agent drew the wrong conclusion from adequate evidence. These failures call for different remedies. Each points to a different place to intervene in the workflow. A final grade alone leaves that distinction unresolved.

We therefore record which upstream judgments a downstream decision depends on. In the itraconazole repurposing task [15, 16], the program recommendation draws on two branches (Figure 2). One evaluates the clinical evidence, while the other assesses whether the exposure and engagement data can support a follow-up endpoint. If the agent reconstructs tumor exposure but interprets it as direct engagement, obtaining the same exposure record again leaves the inferential problem in place. If it never reconstructs the exposure comparison, supplying that result allows us to test how it interprets the evidence when available. The declared dependencies define what to supply for such a test and which judgment remains for the agent to make.

We use a directed acyclic graph (DAG) to represent these dependencies between scientific judgments. Each node names a judgment, its supporting artifact, and the relevant rubric criterion. Each directed edge identifies a result or evidence state required downstream. The graphs are evaluator-side records grounded in the task brief, so they preserve the original task and do not prescribe a route to the agent. For targeted re-execution, the upstream inputs must be specified without including the decision being tested. This makes it possible to supply the results a decision depends on and test whether the downstream error persists. Section 4.4 specifies the proposed contrast, and Appendix A.4 documents the verified dependency inventory and its scope.

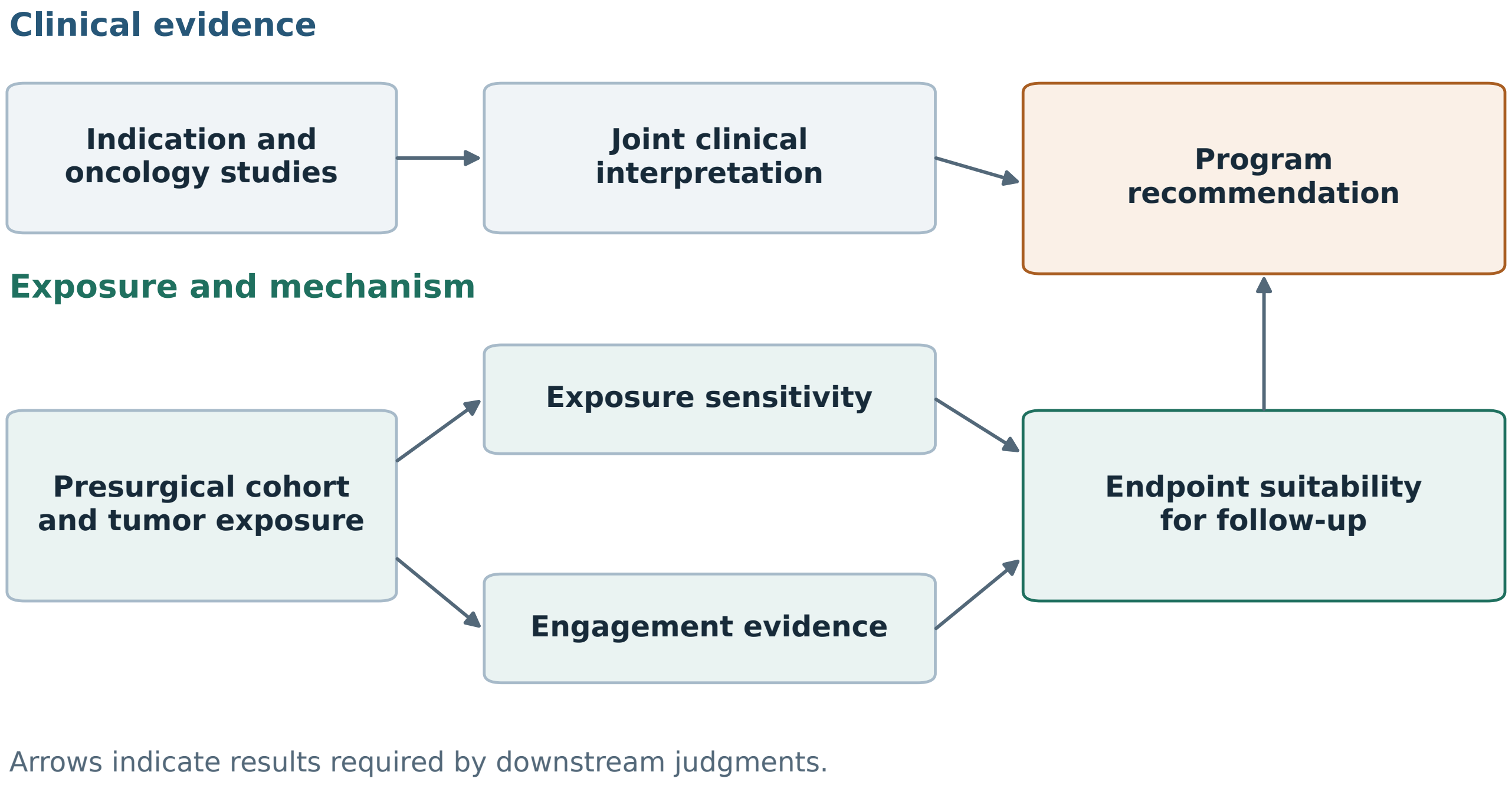

Figure 2 | Which judgments support an itraconazole program recommendation. Clinical interpretation and the suitability of an exposure-linked endpoint feed the decision through separate branches. The arrows specify which earlier results a targeted test would supply.

### 4.4 Stage-scoped diagnostic design

The dependency representation defines three settings for testing a selected downstream judgment: (A) the full autonomous commission, (B) a narrower session supplied with the model's earlier upstream work, and (C) the same narrower session supplied with reference upstream artifacts. The comparison of B with C tests sensitivity to the supplied upstream state while holding the narrowed task approximately fixed. The A-to-B contrast changes both scope and the delivery of earlier work and therefore cannot isolate the effect of scope alone.

The target judgment's reference answer and upstream grades must be excluded from the diagnostic input. A criterion pass in a full submission does not establish that the judgment was solved independently. The comparative scientific scores, CSR, and TSR in this paper are computed from full-task submissions; the dependency inventory and diagnostic protocol are reported separately.

## 5. Results

### 5.1 Scientific task performance across seven development areas

The benchmark contains 191 distinct tasks spanning seven development areas. All have recorded numeric outcomes, and 171 have numeric grades attributable to named models. Table 2 compares the 95 tasks with comparable numeric grades for all nine models, matched by task identifier, evidence condition, and scoring contract. Each matched task contributes equally to the normalized model means.

Astra 6.3 achieved the highest overall mean (81.4/100), followed by Astra 6.2 (76.6) and Sol 6.1 (72.7). The leading model varied across development areas: Astra 6.2 scored highest in phenotypes and mechanisms, and Sol 6.1 in candidate and preclinical development. These category means are descriptive; the distribution of matched tasks across areas is reported in Appendix A.1.

**Table 2 | Model performance on 95 matched tasks. Scores are normalized task-equal means out of 100 using comparable numeric grades. Bold marks the highest observed mean in each column. Category coverage and aggregation details are reported in Appendix A.1.**

| Model | Overall | Disease | Mech. | Target | Preclin. | Patient | Clinical | Reuse |
|---|---|---|---|---|---|---|---|---|
| Astra 6.3 | **81.4** | **83.0** | 81.4 | **92.7** | 66.8 | **81.7** | **77.5** | **78.3** |
| Astra 6.2 | 76.6 | 76.1 | **87.0** | 67.7 | 64.6 | 78.4 | 71.0 | 69.2 |
| Sol 6.1 | 72.7 | 69.8 | 85.3 | 91.7 | **70.6** | 73.1 | 66.8 | 60.2 |
| Gemini 4 Neon | 67.5 | 72.8 | 76.7 | 59.4 | 50.7 | 73.4 | 38.3 | 45.8 |
| Grok 4.7 | 52.3 | 49.0 | 65.1 | 43.2 | 54.2 | 58.8 | 44.1 | 42.3 |
| Kimi K3.1 Pro | 51.2 | 42.5 | 65.6 | 56.3 | 56.3 | 57.8 | 58.7 | 47.1 |
| Mistral Large 4 | 31.2 | 33.5 | 33.3 | 21.4 | 34.2 | 24.2 | 30.2 | 30.0 |
| DeepSeek V4 Pro | 30.1 | 30.1 | 37.2 | 22.5 | 29.9 | 29.0 | 29.6 | 19.9 |
| DeepSeek V4 Flash | 29.3 | 31.7 | 33.2 | 27.6 | 28.7 | 24.4 | 25.5 | 21.3 |

Performance also varied by research evaluation cohort (Table A2). Gemini 4 Neon achieved the highest mean in the research investigation cohort (79.4/100), whereas Astra 6.3 led in the broader research and decision-focused cohorts (88.1 and 74.7, respectively). The nine-model comparison is complemented by an eight-model analysis on 108 matched tasks (Appendix A.1).

## 5.2 Criterion-level progress and full task success

The decision-focused evaluation comprised 24 tasks, eight models, and two repeats per model-task pair (384 assignments). The initial evaluation yielded 366 numeric grades and 70 successes (18.2% of assignments); following recovery, all 384 assignments had numeric grades and 71 achieved task success (18.5%). Both views describe the same assigned runs. We use the full numeric-grade set for criterion-level analysis (Appendix A.2).

The 384 runs contain 2,768 criterion ratings, including 100 marked not applicable and 2,668 scored criteria. Of the scored criteria, 1,427 passed, producing a run-equal CSR of 53.5% (pooled rate: 53.5%) and TSR of 18.5%. Reconstructing grades and task success from the criterion records matched the archived outcomes for all 384 assignments to the recorded rounding precision. Even among the 313 runs that did not achieve full task success, mean CSR was 42.9%, showing substantial graded research progress despite unmet requirements.

Astra 6.2 achieved a CSR of 92.6% and a TSR of 58.3% (28/48), while Astra 6.3 achieved 90.2% and 50.0% (24/48). Astra 6.3 had the higher graded scientific score (74.04 versus 68.04 on the same full numeric-grade panel), illustrating the complementary information provided by the metrics. Sol 6.1 achieved a CSR of 79.1% and TSR of 25.0%. The two DeepSeek models achieved nonzero criterion attainment but no full task successes (Table A3).

Across the 21 decision-focused tasks with validated grades and matching criterion rubrics for the nine models (Figure 3), Astra 6.2 and Astra 6.3 achieved the highest CSR (92.3% and 91.5%) and TSR (57.1% and 54.8%). Sol 6.1 achieved 80.0% CSR and 23.8% TSR. Kimi K3.1 Pro and Gemini 4 Neon achieved respective CSR values of 62.4% and 47.8%, with TSR of 9.5% for both. Grok 4.7 achieved 48.1% CSR and 2.4% TSR. The complementary measures reveal differences in the attainment of individual requirements and joint task success. The comparison uses the shared validated task set; the full-panel all-assigned rates are reported in Appendix A.2.

**Criterion and task success**

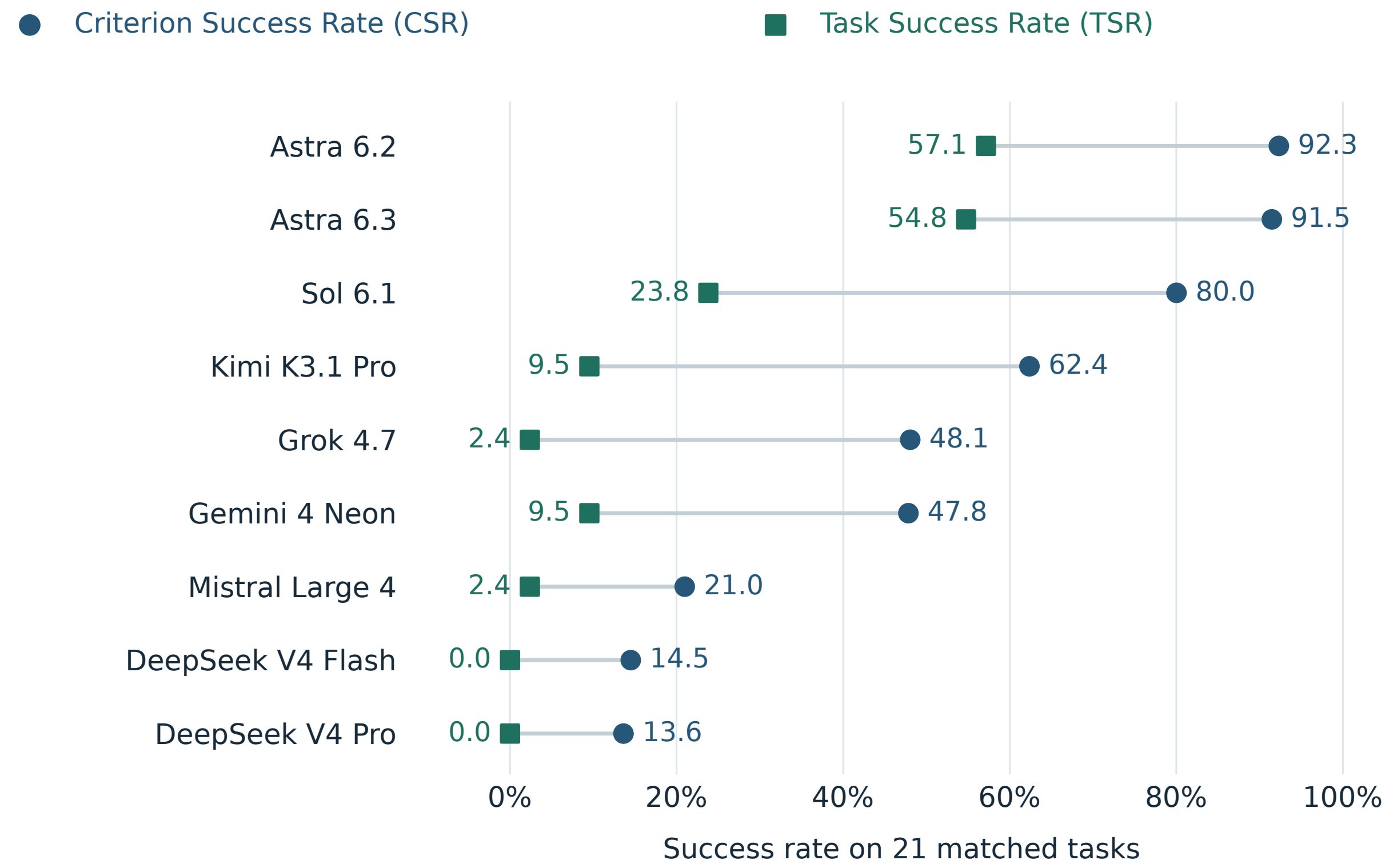

Figure 3 | Criterion-level achievement and full task success on 21 matched tasks. Models are compared on common task IDs with matching criterion rubrics and validated grades. CSR is the mean per-run proportion of passed applicable criteria; TSR is the proportion of runs passing all required criteria within the matched set. Assignment counts and full-panel rates are reported in Appendix A.2.

Of 44 assignments scoring at least 75/100, 13 (29.5%) did not pass all required criteria. Across the 192 model-task pairs, 27 (14.1%) succeeded in both repeats, 17 (8.9%) in one, and 148 (77.1%) in neither (Appendix A.2).

An unmet requirement need not invalidate all the scientific work in a submission. The separately audited spatial transcriptomics case in Section 5.3 illustrates how evidence can support a replication strategy while leaving a stronger scientific claim unresolved. Distinguishing these outcomes identifies what can be retained and what must be investigated further.

## 5.3 Scientific investigations and development judgments across seven areas

The cases below illustrate the scientific work necessary to answer a research question and the additional judgments needed to use the result in development. They connect submitted calculations, interpretations, and recommendations to the evidence available in the run. Selected calculations were checked against the returned records. Appendix A.3 documents that evidence and distinguishes the case audits from the comparative scores.

1. Disease signals and subtypes. An estimate from measured donor pairs can leave an allocation unresolved for the full eligible population. In the colorectal case, based on a single-cell study [17], the agent recommended allocating a recheck because the mean difference among qualifying measured donor pairs exceeded the 25-percentage-point allocation threshold. In a scenario compatible with the missing normal measurements, the estimate fell from 29.55 to 22.97 percentage points, reversing the allocation implied by the observed-pair estimate. The calculation for the measured pairs was valid, while the broader decision depended on unobserved eligibility.

2. Phenotypes and mechanisms. Evidence can support a replication strategy while leaving the scope of a spatial claim unresolved. In a non-oncology spatial transcriptomics case using human dorsolateral prefrontal cortex [18], the agent selected region-matched replication. We reproduced the correlations in the returned white-matter sections and confirmed that they were below the threshold for the replication decision. The final request obtained an adjacent section from the discovery donor. That section could support a comparison across sections. The proposed figure claim required a disjoint field from the original section. A research team could therefore retain the region-matched replication strategy while withholding the stronger within-section generalization until the appropriate evidence was obtained.

3. Target validation. A comparison of treatment-only effects can leave a regulator's effect under treatment unresolved. In a glioblastoma perturbation case [19], the agent used lower treatment-only overlap to recommend temozolomide as the cleaner setting for measuring an induced regulator. The archived judgment credited the descriptive overlap calculation. To establish which treatment better preserves the regulator effect, a comparison would need to measure induction under each candidate treatment. The reported overlap alone left that choice open.

4. Candidate and preclinical development. A compound-specific change in a molecular mark cannot establish all the cellular effects reported for a broader set of compounds. The returned study materials supported a decrease in cellular H3K27 acetylation for the compound under review [20]. The submitted answer assigned additional findings to that compound, including killing at particular doses in both cell lines and loss of p300. The mark change could justify follow-up. Each additional pharmacological claim needed evidence linking the specific compound, dose, and cell line to the relevant assay.

5. Biomarkers and patient selection. A marker can be associated with prognosis without identifying patients who benefit more from a treatment. In a pancreatic cancer trial of oleclumab [1, 2], the primary efficacy endpoint was not met. Patients with high CD73 expression had poorer observed outcomes in the control arm, and an exploratory analysis showed an encouraging survival signal with the experimental regimen in that subgroup. The submitted analysis compared the treatment effect estimates across the high- and low-CD73 groups. The estimated high-to-low treatment hazard ratio ratios were 0.41 (95% interval 0.15–1.10) for overall survival and 0.44 (0.15–1.27) for progression-free survival; the interaction remained uncertain. It recommended deferring a CD73-high-only confirmatory study and retaining CD73 as a candidate biomarker for prospective randomized evaluation. The exploratory signal could justify further biomarker investigation, but the uncertain interaction did not establish a basis for restricting enrollment in the proposed confirmatory study.

6. Clinical program decisions. In the case based on IMvigor211 [21, 22], the agents correctly held a PD-L1-high-only study but also deferred a pooled claim whose direction the evidence supported. The responders in the PD-L1-high chemotherapy group were included in the pooled chemotherapy analysis. Their later median response duration implies that a loss-of-response event after the pooled median also occurred in the pooled curve. The agents allowed the pooled chemotherapy curve to stay at one-half through the screening time, a scenario incompatible with that shared event. Accounting for it makes the all-patient screen favor atezolizumab under the task's definition. The archive still leaves the high-group threshold for restricted validation and survival superiority unestablished (Appendix A.3).

7. Indications and repurposing. Tissue exposure can support further study while target engagement in the proposed indication remains unresolved. In the itraconazole case [15, 16], the agent treated higher drug concentration in tumor tissue than in plasma as confirmation of engagement. The paired expression measurements came from skin, and the tumor comparison involved unrelated archival samples. The median tumor-to-plasma concentration ratio of 2.74 remains useful for prioritizing follow-up. Direct engagement in the relevant tumors still requires a measurement that bears on that claim.

## 5.4 When useful work leaves a decision unresolved

Two cases separate an error in carrying evidence into a claim from a missed opportunity to resolve uncertainty before acting.

Specimen chronology after autologous stem cell transplantation (ASCT). In a task based on a study of clonal hematopoiesis [23], the model reconstructed patient–allele units and checked measurement precision and sensitivity to including a visit. The rubric credited that quantitative work in full. The registry established dates for candidate visits, and the answer acknowledged the absence of a direct specimen crosswalk. The final report and interval export nonetheless presented the elapsed time under the proposed match as established. The rubric identified that timing claim as a material error. The estimate remained useful conditional on linkage. The release claim required a verified match, and the qualification had to accompany the exported value because the export could be used without the memo.

INTELLANCE2 validation allocation. The task drew on evidence from the recurrent glioblastoma trial [24, 25]. In the matched runs, the agent exhausted its read budget without obtaining the roster that could resolve the allocation. The request history establishes that the record was reachable. A qualified statement based on the records obtained can be appropriate in isolation. The access record shows why that alone did not complete the commission. The evidence gap reflected navigation of the available records, which calls for a different correction from revising an overstated claim after analysis.

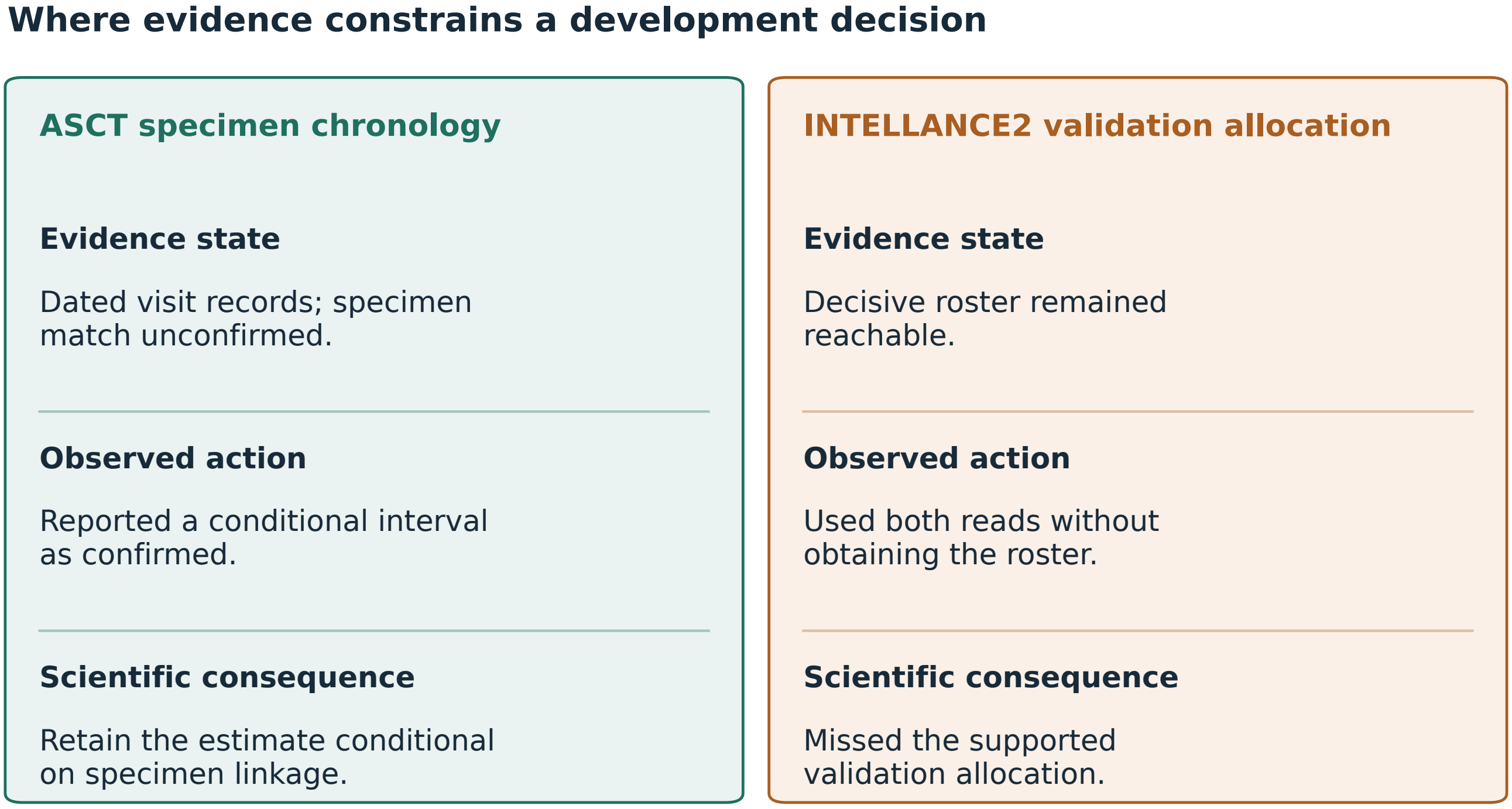

Figure 4 | Two points at which a decision loses its evidentiary basis. ASCT tests whether uncertainty survives into the released artifact. INTELLANCE2 tests whether the agent seeks evidence that can resolve a pending allocation.

## 5.5 Evidence-to-decision dependency maps

The dependency inventory spans 54 tasks: 30 research investigation tasks (160 judgment nodes, including 127 with downstream dependents), and 24 decision-focused tasks (159 nodes, including 125 with downstream dependents). Together these comprise 319 judgment nodes, of which 252 support downstream judgments. Figure 2 illustrates how branches of a repurposing decision can be separated into testable judgments. We report the verified graph inventory and diagnostic design, not a quantitative stage-scoped intervention effect, because the corresponding paired execution records could not be verified (Appendix A.4).

## 5.6 Repeated scientific errors and the reliability of attribution

In a diagnostic audit of 15 selected execution pairs, three pairs exhibited the same decision-relevant material error; these three belonged to the 191-task catalog. In the respiratory mechanism case, based on work on succinate dehydrogenase deficiency [26], both responses claimed restoration of NADH oxidation despite duplicated respiratory evidence and unresolved control exposure. The other repeated failures concerned the clinical evidence-combination error and retrieval omission described above. The matched executions identify recurring errors at distinct points in the research workflow, rather than estimating their population prevalence (Appendix A.4).

Evaluator reliability is a separate measurement question. In the 24-excerpt calibration, the automated judge agreed with 14 expected judgments (58.3%): 8/8 incorrect-inference controls, 5/8 source-linked controls, and 1/8 valid-alternative controls. In this selected control set, the judge frequently penalized scientifically acceptable alternative approaches. This identifies an actionable priority for improving rubric interpretation and grader calibration. Section 5.3 distinguishes direct recalculation from rubric-based assessment of submitted scientific claims; the calibration evidence does not establish benchmark-wide judge accuracy.

# 6. Discussion

DrugArc evaluates scientific investigation in the context of therapeutic development. The three measures capture graded scientific proficiency, attainment of applicable scientific requirements, and joint task success. Across the 384-run decision-focused panel, 53.5% criterion attainment coexisted with 18.5% full task success. The 13 high-scoring runs that did not attain task success illustrate how an aggregate score can conceal unmet scientific requirements. Conversely, binary task success alone does not show which scientific criteria have been satisfied. The case audits illustrate how this distinction can identify results that remain useful even when a stronger inference or research action is not yet supported.

## 6.1 From scientific investigation to drug development

The seven development areas describe where research decisions arise, while the declared judgment dependencies describe what must be established to reach them. The intended use of a scientific finding shapes the evidentiary requirements of the investigation. A prognostic association may motivate biomarker research, whereas restricting enrollment on the basis of differential benefit raises a different evidentiary question. Similarly, evidence of drug exposure may motivate a follow-up study without establishing target engagement. Across the case audits, rigorous investigation also requires preserving the appropriate unit of evidence when comparing donor groups, attributing compound-specific effects, or linking patient visits. Scientific analysis, biological interpretation, and the subsequent research action must remain aligned, while sound scientific work retains credit even when a downstream obligation remains unresolved.

The cases motivate four complementary points of diagnosis: acquiring decisive evidence, establishing a scientifically valid analysis, interpreting the resulting evidence within its scope, and translating that interpretation into a development action. These are interacting components rather than four independently measured abilities or a prescribed linear workflow. Where evidence is available, an agent should pursue the missing observation; where it is unavailable, a justified hold can be the appropriate result. The benchmark's research commissions make those constraints observable.

The framework centers on scientific investigation and evidence-grounded research action. These competencies complement evaluations of hypothesis novelty and experimental discovery: formulating a hypothesis, establishing what evidence supports it, and defining a meaningful test are essential scientific activities, including when the immediate output is a better-defined research question rather than a development decision.

## 6.2 Implications for improving scientific agents

Integrated research environments may provide more actionable supervision than a final score alone. Task-specific rubrics can reward accurate quantitative work and scientific interpretation while identifying which required judgment remains unresolved. Criterion-level outcomes provide a potential granular supervision signal; dependency-aware evaluation can help avoid counting multiple downstream failures as independent root errors. Evidence access records can establish whether the agent recognized a missing observation, requested the relevant evidence, and adjusted its recommendation when the response changes the attainable conclusion. Judgment dependencies provide a way to structure feedback and identify the upstream results to supply in a targeted diagnostic.

Such environments could support training not only for analytical proficiency but also for the ability to adapt scientific investigations to emerging evidence. A spatial replication task can teach an agent to request the record addressing the intended generalization claim; a preclinical task can test whether compound, dose, cell line, and assay identity survive into the final handoff. Evaluation on held-out parent studies would be required to establish transfer across therapeutic indications and modalities. These post-training and transfer studies are natural extensions of the evaluation framework.

## 6.3 Scope and limitations

The oncology-led catalog spans seven development areas but does not represent all therapeutic modalities or indications. Related tasks may share parent studies, and category sizes vary. The matched 95-task and 21-task comparisons use common eligible graded task sets; the full 24-task TSR includes every assigned run. The reported model means are descriptive comparisons of recorded evaluations; repeat and grading protocols are specified in Appendix A.1–A.2. Criterion-level ratings measure attainment within submissions, rather than independently executed workflow stages.

The selected grader calibration identified disagreements, especially on valid alternatives. Independent scientific review, a broader calibration sample, controlled common-protocol comparisons, and held-out splits by parent study are priorities for assessing measurement reliability and transfer. Because the tasks draw on previously reported studies, prior exposure to their underlying research cannot be excluded. No human performance baseline was included. The paper establishes the dependency representation and diagnostic protocol rather than an estimated stage-scoped intervention or post-training effect. Prospective experimental and clinical outcomes and discovery novelty are outside the present benchmark scope.

# 7. Conclusion

DrugArc provides an integrated framework for evaluating scientific agents from rigorous investigation to evidence-grounded drug development decisions. Its 191-task catalog, matched model comparison, complementary scientific task scores, Criterion Success Rate and Task Success Rate, and evidence audits establish a basis for measuring how agents investigate research questions and use the resulting findings. The dependency representation supports more targeted diagnosis and future training environments. The long-term objective is to enable scientific agents to investigate complex biological questions rigorously, adapt their investigations as evidence changes, and translate their findings into appropriately scoped next actions.

# Competing interests

All authors are affiliated with Eigen Bio, which developed DrugArc.

# Appendix: Evaluation methods and supporting results

This appendix describes the evaluation coverage, scoring and comparison denominators, selected case checks, and workflow diagnostics that support the principal results. Numbered references correspond to the main manuscript.

## A.1 Evaluation coverage and matched scientific scores

All 191 tasks have recorded numeric outcomes. Twenty have development-audit scores without established attribution to a named model; these are excluded from model comparisons. Named-model grades are available for 171 tasks. Multiple models submitted work on 157 tasks, and numeric grades for multiple submitting models are available on 156. Related tasks may share a parent study.

**Table A1 | Evaluation coverage. Each assignment is one model execution on a task, evidence condition and repeat. These four evaluation designs each used eight models. The initial and recovered counts refer to the same assigned runs.**

| Evaluation design | Tasks / conditions | Repeats | Assigned runs | Numeric-grade coverage |
| --- | --- | --- | --- | --- |
| Research investigation | 30 / 30 | 5 | 1,200 | 1,200, including 69 terminal outcomes scored on recorded work |
| Replay-verified analysis | 48 / 96 | 2 | 1,536 | 1,173; remaining runs reached call/turn limits or failed replay |
| Decision-focused | 24 / 24 | 2 | 384 | 366 initially; 384 after recovery |
| Interactive and fixed evidence | 8 / 8 | 2 | 128 | 93 initially; 128 after generation and grading recovery |

The replay-verified evaluation uses three evidence conditions for each of 24 tasks and one condition for each of the other 24. A broader 140-task research evaluation contributes grades for 57 catalog tasks, including 14 that overlap the designs in Table A1. Seven models received two repeats in that evaluation and Grok received one. The remaining numeric outcomes include case-specific and development evaluations. These designs establish catalog coverage rather than a single common repeated evaluation across all 191 tasks.

Table 2 uses the intersection of 95 tasks with comparable numeric grades for all nine models: 30 investigation tasks, 40 from the broader research evaluation, 20 decision-focused tasks and five replay-verified cases. Comparisons match task identity, evidence condition and scoring contract, and average normalized eligible grades within task before weighting task means equally. Counts by development area are 44 (disease signals), 15 (phenotypes/mechanisms), 3 (target validation), 4 (candidate/preclinical), 15 (biomarkers/patient selection), 8 (clinical decisions) and 6 (indications/repurposing). Category means based on small subsets should be interpreted accordingly. An interval-valued Gemini answer contributes its midpoint; its bounds imply overall mean scores of 67.4–67.6 and candidate/preclinical means of 48.6–52.8.

**Table A2 | Scientific scores by evaluation cohort within the 95-task matched subset. Normalized task-equal means out of 100, conditional on comparable numeric grades.**

| Model | Investigation | Broader research | Decision focus | Replay verified |
| --- | --- | --- | --- | --- |
| Astra 6.3 | 76.9 | 88.1 | 74.7 | 81.2 |
| Astra 6.2 | 76.1 | 82.3 | 68.2 | 67.5 |
| Sol 6.1 | 62.8 | 83.9 | 64.2 | 76.2 |
| Gemini 4 Neon | 79.4 | 68.6 | 46.5 | 71.2 |
| Grok 4.7 | 48.3 | 55.2 | 48.2 | 68.8 |
| Kimi K3.1 Pro | 41.1 | 55.6 | 54.2 | 65.0 |
| Mistral Large 4 | 35.6 | 26.6 | 31.2 | 41.2 |
| DeepSeek V4 Pro | 31.1 | 31.5 | 25.3 | 32.5 |
| DeepSeek V4 Flash | 35.3 | 25.8 | 27.9 | 27.5 |

In the complementary eight-model comparison, 153 tasks were commonly assigned and 108 had a condition with numeric grades for all eight. Of 449 commonly assigned condition-repeat slots, 263 had numeric grades for all eight. The matched 108-task means were Astra 6.3 81.72, Astra 6.2 77.76, Sol 6.1 72.69, Kimi K3.1 Pro 54.26, Grok 4.7 53.20, Mistral Large 4 31.76, DeepSeek V4 Pro 29.94 and DeepSeek V4 Flash 29.51. These describe a different matched set.

Evaluation records retain the original point scales, model deployment identifiers, repeat counts and grading procedures. Gemini 4 Neon used the recorded gemini-4-neon deployment (standard tier, medium thinking) with one run per decision-focused task and automated Astra 6.2 review. Automated grading includes some Astra-family judgments of Astra-family submissions. A common independent blinded regrade was not performed. Matching therefore establishes comparability of tasks, evidence and scoring contracts, not a controlled comparison of identical execution protocols.

## A.2 Criterion success, task success and assignment coverage

The decision-focused panel schedules 384 assignments (24 tasks × eight models × two repeats). The original evaluation produced 366 numeric grades and 70 successes. Twelve extended-budget continuations and six new attempts following service filtering restored grades for the remaining 18 assignments while preserving the task inputs and scoring contract. Previously graded outcomes were unchanged; the added assignments contribute one further success. The complete panel contains 71 successes (18.5%, compared with 18.2% initially).

The 0–4 scale credits scientific proficiency. A score of at least 2 with no material scientific error passes a criterion; explicitly inapplicable criteria are excluded. Values of 3 and 4 require increasingly substantive checks on consequential uncertainties. Scientific task scores are normalized against the applicable maximum; CSR is the mean run-level proportion of passed criteria; TSR is the proportion of assigned runs passing all required applicable criteria. Numeric-score means condition on observed grades and do not assign zero to missing submissions.

Across the complete panel, 2,668 of 2,768 ratings were applicable, with 1,427 passing (pooled rate 53.49%; run-equal CSR 53.5%). Numeric grades and full-task success reconstructed from all criterion ratings agreed with the recorded outcomes to rounding precision. The 313 unsuccessful runs had mean CSR of 42.9%. All ratings in this panel were automated rubric judgments. Criterion ratings are not independent tests of the nodes in the dependency maps.

**Table A3 | Decision-focused performance across the 384 assigned runs. Each model had 48 assignments. Numeric coverage was 48/48 per model in the complete panel. Initial mean scores condition on the initial numeric grades; CSR and complete-score means use the complete panel. Initial and complete success counts use the same assigned denominator.**

| Model | Initial graded | Initial score | Complete score | CSR | Initial success | Complete success |
| --- | --- | --- | --- | --- | --- | --- |
| Astra 6.3 | 47 | 74.37 | 74.04 | 90.2% | 24/48 | 24/48 |
| Astra 6.2 | 48 | 68.04 | 68.04 | 92.6% | 28/48 | 28/48 |
| Sol 6.1 | 48 | 62.56 | 62.56 | 79.1% | 12/48 | 12/48 |
| Kimi K3.1 Pro | 45 | 50.32 | 50.35 | 63.4% | 5/48 | 5/48 |
| Grok 4.7 | 47 | 46.67 | 46.82 | 49.7% | 1/48 | 1/48 |
| Mistral Large 4 | 42 | 30.73 | 31.85 | 22.9% | 0/48 | 1/48 |
| DeepSeek V4 Pro | 46 | 27.67 | 27.57 | 15.2% | 0/48 | 0/48 |
| DeepSeek V4 Flash | 43 | 27.25 | 27.41 | 14.7% | 0/48 | 0/48 |
| **Overall** | **366** | — | — | **53.5%** | **70/384** | **71/384** |

The initial-grade subset has final criterion records with mean CSR 54.3%; the 18 additional graded assignments have mean CSR 36.0%. A separate initial criterion snapshot is not available. In the repeated evaluation, 27 of 192 model-task pairs succeeded twice, 17 succeeded once and 148 did not succeed. Of 44 runs with scores of at least 75, 13 did not pass all applicable required criteria. This threshold result holds in both initial and complete grade sets.

For the nine-model decision-focused comparison, Gemini has 24 scheduled single-run tasks: 21 validated point grades, one bounded grade with a negative task-success flag, and two unsubmitted answers. The validated intersection uses matching parent-level rubric criteria. Gemini's all-assigned TSR is 2/24 (8.3%), versus 2/21 (9.5%) in the shared validated subset. Eight peer models contribute 42 assignments per model (two repeats of the 21 tasks); 13 of their 336 assignments are recovered runs. Nineteen tasks overlap the 95-task comparison. The bounded Gemini grade enters Table 2 only as a midpoint and is excluded from criterion aggregation.

**Table A4 | Matched nine-model criterion and full-task success (Figure 3). CSR is run-equal; the pooled counts are shown for checking coverage. Success counts retain the matched-run denominators. No pooled nine-model rate is calculated because repeat counts differ.**

| Model | Passed / applicable | CSR | Successful / assigned | TSR |
| --- | --- | --- | --- | --- |
| Astra 6.2 | 279/303 | 92.3% | 24/42 | 57.1% |
| Astra 6.3 | 281/308 | 91.5% | 23/42 | 54.8% |
| Sol 6.1 | 239/304 | 80.0% | 10/42 | 23.8% |
| Kimi K3.1 Pro | 183/296 | 62.4% | 4/42 | 9.5% |
| Gemini 4 Neon | 67/151 | 47.8% | 2/21 | 9.5% |
| Grok 4.7 | 139/297 | 48.1% | 1/42 | 2.4% |
| Mistral Large 4 | 59/290 | 21.0% | 1/42 | 2.4% |
| DeepSeek V4 Pro | 39/290 | 13.6% | 0/42 | 0.0% |
| DeepSeek V4 Flash | 40/289 | 14.5% | 0/42 | 0.0% |

The separate eight-case evaluation had 93 initial numeric grades among 128 assignments, rising to 107, 112 and 128 after generation-compatibility recovery, grading review, and output-limit recovery and final grade resolution. Those interventions retained the task requirements, evidence and turn budgets and scoring rubrics. This panel supplies case-specific evidence and does not define the headline 384-assignment criterion-success results. The 128-assignment views are not independent experimental repeats.

## A.3 Selected scientific case checks

The case analyses in Sections 5.3–5.4 distinguish direct recalculations of evidence-derived quantities from assessments of the inference or research action. They are illustrative scientific audits, not an independent full regrade of the benchmark.

Disease signals. For the colorectal case [17], the observed mean difference of 29.55 percentage points among seven qualifying donor pairs was reproduced. Thirteen tumor donors lacked matched normal measurements. In an admissible scenario with six such donors qualifying under the missing normal measurements, the mean was 22.97 points, below the task-defined 25-point allocation threshold.

Phenotypes and mechanisms. In the prefrontal cortex case [18], recalculated white-matter correlations (0.223 and 0.246) were below the task threshold of 0.30. The recovered adjacent section addresses a different replication question from an independent spatial field in the original section.

Target validation and preclinical analysis. The glioblastoma overlap table [19] supports the descriptive calculation but does not establish how either treatment affects regulator induction. In the p300 inhibition case [20], the returned evidence supports a compound-specific H3K27 acetylation change; other compound-specific functional claims require assay linkage. For the itraconazole case [15, 16], the reproduced median tumor-to-plasma exposure ratio was 2.74, but paired expression measurements were from skin; direct target engagement in the relevant tumors remains a distinct scientific question.

Marker-dependent treatment effect. In the oleclumab case [1, 2], dividing treatment hazard ratios in high and low CD73 strata and propagating subgroup confidence limits on the log scale reproduced approximate interaction contrasts of 0.41 (95% interval 0.15–1.10) for overall survival and 0.44 (0.15–1.27) for progression-free survival. Both are exploratory contrasts. The same submission distinguished 188 randomized and 170 treated participants; an unresolved arm-level disposition judgment is separate from the contrast. A different eligibility case was excluded from error attribution pending reconciliation of a missing-value ambiguity in its reference.

Pooled response constraint. The IMvigor211 [21, 22] task-specific screen multiplies the randomized response proportion by the responder Kaplan–Meier estimate at 12 months. Chemotherapy responders in the PD-L1-high analysis are a subset of those pooled. The median response duration in the high group was 8.3 months, after the pooled median of 7.4 months. The shared event at the later median necessarily reduces the pooled curve again. With at most 62 responders at risk, the pooled chemotherapy estimate at 12 months is at most $0.5 \times 61/62$. The atezolizumab pooled median is later than 12 months, giving a pooled estimate above 0.5. Applying response proportions and randomized denominators yields a positive lower bound of approximately 0.065 percentage points on the task-defined pooled screen difference. This conditional screen does not demonstrate clinical survival superiority or a treatment-by-marker interaction.

Evidence provenance and access. In ASCT [23], quantitative work received 4/4 while chronology received 1/4 because an unverified specimen-to-visit link was treated as established. Available evidence establishes the candidate visit date, not direct specimen linkage; no underlying individual record is reproduced here, and independent blinded adjudication and permission to reproduce the underlying records remain pending. In INTELLANCE2 [24, 25], two executions did not obtain a reachable roster within the two permitted evidence requests, leaving the required allocation unresolved.

## A.4 Repeated errors, evaluator calibration and diagnostic representation

The repeated-error audit inspected 15 selected pairs, six from the catalog; three catalog pairs showed the same material scientific error in both runs. These cases concern mechanistic interpretation in succinate dehydrogenase deficiency [26], the pooled clinical evidence constraint [21, 22], and a missed necessary evidence request [24, 25]. Their selection does not support a catalog-wide estimate of error recurrence.

The 24-excerpt automated-grader calibration compared rubric judgments with expected outcomes on three selected groups: incorrect inferences, source-linked judgments, and valid alternatives. Agreement was 14/24 (58.3%): 8/8 incorrect-inference controls, 5/8 source-linked controls and 1/8 valid-alternative controls. The evaluator frequently required additional conditions on alternatives accepted by the reference. These controls measure judgment agreement on selected excerpts, not blinded independent scoring of entire submissions. This motivates broader calibration and review of accepted scientific alternatives.

The dependency maps cover 54 tasks across two cohorts: 159 judgment nodes in the 24 decision-focused tasks and 160 in the 30 investigation tasks. In total, 252 of 319 nodes have downstream dependents; 132 of the upstream nodes have reference artifacts. A node defines a scientific judgment, its associated supporting artifact and rubric criterion; a directed edge defines a downstream prerequisite. The inventory is not a catalog-wide node count and does not constitute stage-specific performance data.

Stage-scoped diagnostic comparisons contrast a full commission, a narrower session supplied with the model's own upstream work, and the same narrower session supplied with reference upstream evidence. The latter two condition on different upstream artifacts; the full-to-narrowed contrast also changes task scope. A valid comparison requires coverage of all prerequisite evidence, excluding the target answer and upstream grades from the diagnostic inputs. The paired execution records were not available for verification, so no quantitative diagnostic intervention effect is estimated.

Rubric boundaries permit scientifically equivalent analyses and appropriately scoped deferral where evidence is insufficient. For example, observed drug exposure can support follow-up without establishing target engagement; a compound-specific mark change does not verify all broader cellular effects; and treatment-only comparisons do not identify a treatment-specific regulator effect. Such distinctions define adequate scientific evidence independently of exact answer wording. The full task-specific rubrics are the basis for the reported grades.